\pdfoutput=1
\documentclass[10pt, conference, letterpaper]{IEEEtran}
\IEEEoverridecommandlockouts
\usepackage{amsthm,amsmath,amssymb,amsfonts}
\usepackage{algorithmic}
\usepackage{algorithm}
\usepackage{textcomp}
\usepackage[utf8]{inputenc}
\usepackage{graphicx}
\usepackage{hyperref}
\usepackage{cleveref}
\usepackage[compress]{cite}
\usepackage{xspace}
\usepackage{bbm}
\usepackage{multirow}
\usepackage[table]{xcolor}
\usepackage{booktabs}
\usepackage{diagbox}
\usepackage{eso-pic}

\theoremstyle{definition}

\newcommand{\sys}{\textsc{Peeler}\xspace}

\begin{document}

\AddToShipoutPictureFG*{%
  \AtTextUpperLeft{%
    \put(0,\LenToUnit{0.22in}){%
      \parbox{\textwidth}{\centering\footnotesize
        Published in IEEE INFOCOM 2026. Final version available at DOI: \href{https://doi.org/10.1109/INFOCOM59046.2026.11571338}{10.1109/INFOCOM59046.2026.11571338}.
      }%
    }%
  }%
  \AtTextLowerLeft{%
    \put(0,\LenToUnit{-0.52in}){%
      \parbox{\textwidth}{\centering\scriptsize
        \copyright~2026 IEEE. Personal use of this material is permitted. Permission from IEEE must be obtained for all other uses, in any current or future media, including reprinting/republishing this material for advertising or promotional purposes, creating new collective works, for resale or redistribution to servers or lists, or reuse of any copyrighted component of this work in other works.
      }%
    }%
  }%
}

\title{A Needle in a Haystack: Defending Federated Learning Backdoor Attacks via Orthogonal Subnetwork Pruning}

\author{
\IEEEauthorblockN{
Zihan Ma\IEEEauthorrefmark{2},
Guangchi Liu\IEEEauthorrefmark{2}\IEEEauthorrefmark{1},
Xiangyu Xu\IEEEauthorrefmark{2},
Shaofeng Li\IEEEauthorrefmark{2},
Zhen Ling\IEEEauthorrefmark{2},
and Junzhou Luo\IEEEauthorrefmark{2}\IEEEauthorrefmark{3}
}
\IEEEauthorblockA{
\IEEEauthorrefmark{2}School of Computer Science and Engineering, 
Southeast University, China\\
}
\IEEEauthorblockA{
\IEEEauthorrefmark{3}School of Computing and Artificial Intelligence, 
Fuyao University of Science and Technology, China\\
}
\IEEEauthorblockA{
\{zihan\_ma, gc-liu, xy-xu, shaofengli, zhenling, jluo\}@seu.edu.cn
}
\IEEEauthorblockA{
\IEEEauthorrefmark{1}Corresponding author.
}
}

\maketitle

\begin{abstract}
Federated Learning (FL) enables collaborative model training without exposing private data, but remains vulnerable to backdoor attacks, where malicious clients inject backdoor updates into the global model.
Detecting such attacks is challenging due to the noisy and heterogeneous nature of benign updates obscuring backdoor patterns.
To this end, we propose \sys, a lightweight backdoor defense framework that accurately identifies backdoor by dynamically isolating normal model weights orthogonal to malicious ones within client-submitted updates.
\sys employs circuit discovery to prune subnetworks associated with the main task, and utilizes gradient-based layer selection to eliminate layers that are non-critical for backdoor objective adaptation. 
The remaining parameters are then flattened into feature vectors, enabling distance-based anomaly detection across client-submitted model updates.
To validate \sys, we perform a Neural Tangent Kernel (NTK)-based analysis, showing that \sys effectively retains backdoor-relevant weights while filtering out benign ones.
Experiments across diverse scenarios and recent defense benchmarks demonstrate the superiority of \sys.
\sys reduces the Attack Success Rate (ASR) to 2.79\% on average, significantly outperforming the prior state-of-the-art defense (11.48\% for FLAME). 
Even under highly heterogeneous data distributions (with Dirichlet parameter $\alpha = 0.3$), \sys achieves an ASR of 10.4\%, compared to the prior state-of-the-art defense (27.3\% for FLTracer).
\end{abstract}


\section{Introduction}

Federated Learning (FL) allows multiple participants (clients) to collaboratively train a global model while keeping the data on their own edge devices, enabling a privacy-preserving and communication-efficient machine learning paradigm operating in networked systems.
As modern smart devices have increasingly powerful computational capabilities (e.g., high-performance CPUs/GPUs) and 5G networks become widely adopted, FL has achieved success in mobile edge computing applications, such as next word prediction in Google's Gboard, recommendation systems, and healthcare analytics.~\cite{guanInputIntegrityAuthentic2025, liVaniKGVanishingKey2025, weiFederatedLearningDifferential2020}.

On the other hand, the privacy-preserving nature of the FL paradigm also renders it particularly vulnerable to backdoor attacks, in which malicious clients inject poisoned data or manipulate local model updates to implant hidden triggers into the global model \cite{liInvisibleBackdoorAttack2021, zhongImperceptibleBackdoorAttack2022}.
These attacks cause the model to perform normally on benign inputs, while producing attacker-specified outputs when trigger patterns are present—often without degrading the model's performance on standard evaluation metrics \cite{liuTrojaningAttackNeural2018}.
More recently, increasingly advanced and stealthy backdoor injection methods have emerged, employing dynamically evolving triggers that are more difficult to detect \cite{nguyenIBAIrreversibleBackdoor2023}.
Unlike centralized machine learning paradigms, where model owners have full access to training data and can directly inspect it for anomalies, FL servers receive only model weight updates from clients \cite{bhagojiAnalyzingFederatedLearning2019}, making backdoor detection significantly more challenging.

Existing backdoor detection methods in FL primarily rely on analyzing statistical properties of the entire client-submitted model weights, often coupled with clustering algorithms to distinguish malicious clients from benign ones~\cite{zhangFLTracerAccuratePoisoning2024, miaoEfficientSecureFederated2024}. However, these approaches face several critical limitations that significantly undermine their effectiveness against recent and more sophisticated backdoor attack strategies.

\textbf{(L1) Obfuscation by Benign Variations:} Current detection methods rely on global statistical indicators, such as parameter deviations or gradient updates across the entire model, to identify malicious clients. However, these indicators are often obscured by substantial noise stemming from benign variations in training dynamics. As a result, the relatively subtle backdoor updates can be easily obscured, making it difficult to reliably distinguish malicious clients from legitimate ones. 

\textbf{(L2) Vulnerability to Adaptive Attacks:} Most existing detection methods operate under the assumption that backdoor patterns embedded in client model weights remain static. 
However, recent advances in backdoor injection techniques~\cite{zhongImperceptibleBackdoorAttack2022,zhangA3FLAdversariallyAdaptive2023,liDarkFedDatafreeBackdoor2024} have introduced adaptive mechanisms that allow adversaries to evade detection.
For example, 3DFed~\cite{li3DFedAdaptiveExtensible2023} employs a multi-layer adaptive backdoor framework that continuously modifies its trigger patterns throughout training, achieving over 99\% Attack Success Rate (ASR) against state-of-the-art defenses like FLAME~\cite{nguyenFLAMETamingBackdoors2022}.

To address these limitations, we propose \sys, a lightweight defense method that precisely and adaptively captures backdoor-related updates within the complex training dynamics in FL.
To address \textbf{L1}, \sys models the main and backdoor objectives as incremental learning tasks, where each task corresponds to a distinct subnetwork within the original neural network.
Using a small auxiliary dataset (less than 1\% of the full dataset) held by the server, \sys prunes each submitted model update to retain only the critical parameters associated with backdoor-related subnetworks.
This pruning significantly reduces the parameter space compared to the original model, allowing \sys to isolate the subtle backdoor-related updates amid noisy and heterogeneous training dynamics.
Notably, the auxiliary dataset is a \textbf{standard setup} in FL to monitor model convergence on the server side and assumed to mirror the clean data distribution of clients~~\cite{caoFLTrustByzantinerobustFederated2020, maFederatedLearningUnreliable2021, zhangFLTracerAccuratePoisoning2024}.

To address \textbf{L2}, \sys leverages its lightweight design to perform subnetwork identification for each client-submitted model updates every FL aggregation round, adaptively retaining parameters exhibiting anomalous update dynamics within the resulting backdoor-relevant subnetwork.
By leveraging a Neural Tangent Kernel (NTK)-based analysis to uncover the inherent orthogonality between malicious and benign updates, we theoretically show that this dynamic pruning strategy enables \sys to effectively capture evolving backdoor patterns throughout the FL process.

To develop \sys, we address three key technical challenges. The \textbf{first challenge} is distinguishing the backdoor-related subnetwork of malicious clients from benign ones without access to backdoor data samples. Directly comparing full model weights is noisy due to benign training dynamics. To overcome this, we leverage circuit discovery techniques to prune the main task-related neural circuits from the network, isolating residual components that are main task-irrelevant and significantly reducing the feature space for anomaly detection.

The \textbf{second challenge} is further refining the residual subnetwork to isolate only backdoor-related parameters, as residual weights still contain noisy parameters that interfere with distance computations. We tackle this by applying an average gradient-based layer selector, which identifies critical layers within the residual subnetwork. By analyzing cross-task gradients during aggregation, \sys selects layers with the highest weight norm shifts, yielding a compact feature representation focused on parameters involved in backdoor adaptation.

The \textbf{third challenge} is theoretically validating \sys’s effectiveness, especially against adaptive attacks like gradient masking or evolving triggers. We employ a Neural Tangent Kernel (NTK)-based analysis to decompose client updates at each FL round, demonstrating that backdoor-related weights remain orthogonal to main task-related weights as long as backdoor functionality is intact~\cite{jacotNeuralTangentKernel2018, zhangExploringOrthogonalityLinearity2024}. This orthogonality underpins the effectiveness of \sys’s pruning strategy in capturing backdoor-specific dynamics and resisting obfuscation from adaptive attacks.

We conduct extensive experiments across a diverse set of backbone model–dataset combinations and recent backdoor attack/defense benchmarks.
On average, \sys achieves over 90\% detection accuracy in distinguishing malicious from benign clients across various deployment settings.
It reduces the Attack Success Rate (ASR) to just 2.79\%, significantly outperforming the prior state-of-the-art defense FLAME~\cite{nguyenFLAMETamingBackdoors2022}, which reports an ASR of 11.48\% under the same conditions.
Moreover, under highly heterogeneous data distributions—simulated using a Dirichlet partition with $\alpha = 0.3$—\sys demonstrates strong robustness, maintaining an ASR of only 10.4\%, compared to 27.3\% for prior state-of-the-art defense FLTracer~\cite{zhangFLTracerAccuratePoisoning2024}.

The main contributions of this paper are as follows:

\begin{itemize}

    \item We propose \sys, a lightweight backdoor defense framework for FL that adaptively and accurately detects backdoor-related updates throughout the training process, enabling robust defense against a various backdoor attacks as well as highly non-i.i.d. environments.

    \item By integrating circuit discovery, average gradient-based layer selection, \sys effectively prunes backdoor-irrelevant subnetwork arising from benign training dynamics at each aggregation round, enabling focused detection of anomalous update patterns tied to backdoor behaviors.

    \item We conduct a theoretical analysis using Neural Tangent Kernel (NTK) theory, revealing an inherent orthogonality between benign and malicious updates, thereby justifying the pruning strategy adopted by \sys.

\end{itemize}

The authors have provided public access to their code and data at https://github.com/mzhyui/A-Needle-in-a-Haystack.

\section{Related Works}

Current federated learning backdoor server-side defenses can be categorized into three main approaches. 
\textit{Global indicator-based methods}, such as TAG~\cite{wangInvariantAggregatorDefending2022}, FLTrust~\cite{caoFLTrustByzantinerobustFederated2020}, Median-Krum~\cite{colosimoMediankrumJointDistancestatistical2023}, and other Byzantine-robust approaches~\cite{ozdayiDefendingBackdoorsFederated2021}, detect malicious clients by applying global statistical indicators, such as weight norms, coordinate-wise medians, or distance-based scores, to flag clients whose submitted updates exceed predefined thresholds as malicious.
\textit{Clustering-based methods}, including FreqFed~\cite{fereidooniFreqFedFrequencyAnalysisBased2024}, FLAME~\cite{nguyenFLAMETamingBackdoors2022}, FLTracer~\cite{zhangFLTracerAccuratePoisoning2024}, and OOD-based detectors~\cite{liBackdoorIndicatorLeveragingOOD2024}, convert client updates into feature vectors and apply clustering algorithms to detect outliers indicative of malicious behavior.
\textit{Adversarial training-based methods}, such as ADFL~\cite{zhuADFLDefendingBackdoor2023}, BadCleaner~\cite{zhangBadCleanerDefendingBackdoor2024}, and related work~\cite{quanEnhancingRobustnessFederated2022}, explicitly train models to recognize backdoor patterns using poisoned updates as adversarial examples.

On the other hand, however, recent sophisticated attacks specifically target these defense mechanisms through adaptive strategies. 
For example, Neurotoxin \cite{zhangNeurotoxinDurableBackdoors2022} and A3FL \cite{zhangA3FLAdversariallyAdaptive2023} achieve persistence by exploiting parameter subspaces orthogonal to benign gradients, making backdoors durable even after poisoning stops. 
IBA \cite{liInvisibleBackdoorAttack2021} employs adaptive trigger optimization to evade norm-based detection, while 3DFed \cite{li3DFedAdaptiveExtensible2023} implements multi-layer backdoor frameworks that can implant multiple covert indicators across different network layers to dynamically adjust detection evasion modules.

These sophisticated strategies often render global indicator- and clustering-based defenses ineffective due to their limited granularity and susceptibility to training noise.
Meanwhile, adversarial training-based methods suffer from high computational overhead and often fail to generalize to novel or unseen attack strategies, limiting their practicality in real-world FL deployments.
In comparison, \sys offers a lightweight yet effective alternative by adaptively capturing anomalous patterns strongly correlated with backdoor behavior, without requiring prior knowledge of the attack or incurring significant computational cost.

\section{Preliminary}
In this section, we introduce preliminary knowledge supplements the \sys, including Neural Network Circuit, Neural Tangent Kernel (NTK), and Model Agnostic Meta Learning (MAML).

\subsection{Circuit Discovery}
In neural network (NN) dynamics research, a \textit{circuit} refers to a connectivity pattern of neuron activations in a NN that captures fine-grained variations across different tasks~\cite{keSubnetworkDiscoverySoftmasking2023, marksSparseFeatureCircuits2024}.

A circuit corresponding to a task $\mathcal{T}_i$ can be discovered using a metric known as the \textit{Indirect Effect} (IE)~\cite{marksSparseFeatureCircuits2024}.
Specifically, given a neuron $a$ and two tasks $\mathcal{T}_i$ and $\mathcal{T}_j$, each with associated inputs and labels, the IE quantifies the task-dependent activation shift of $a$, defined as
\begin{align}
    \text{IE}(a, \mathcal{T}_i, \mathcal{T}_j) = \log p(y_j| x, a^{(\mathcal{T}_j)}) - \log p(y_i| x, a^{(\mathcal{T}_i)}),
\label{eq:IE1}
\end{align}
where $\log p$ denotes the log-likelihood of the neural network, and $a^{(\mathcal{T}_k)}$ is the activation of neuron $a$ under task $\mathcal{T}_k$.
Following \cite{marksSparseFeatureCircuits2024}, this quantity can be approximated using the first-order Taylor expansion as
\begin{align}
\widehat{\text{IE}}(a, \mathcal{T}_i, \mathcal{T}_j) \approx \nabla \text{IE}|_a \cdot \left(a^{(\mathcal{T}_j)} - a^{(\mathcal{T}_i)}\right),
\label{eq:IEtaylor}
\end{align}
where $\nabla \text{IE}|_a$ is the gradient of IE with respect to neuron $a$.
By applying soft-masking operations $\mathbbm{1}(\widehat{\text{IE}} > \tau)$ with a threshold $\tau$ on the IE scores of neurons, sparse connectivity maps (i.e., circuits) can be constructed to distinguish neurons associated with task $\mathcal{T}_i$ from those related to $\mathcal{T}_j$.

In the context of FL backdoor detection, the clean and backdoor tasks correspond to $\mathcal{T}_{\text{clean}}$ and $\mathcal{T}_{\text{bad}}$, respectively, enabling the isolation of main task-specific circuits from those containing backdoor-relevant components.

\subsection{Neural Tangent Kernel}
The Neural Tangent Kernel (NTK) is an analytical framework for characterizing the learning dynamics of neural networks by linearizing their behavior around initialization.
Given a neural network function \( f(x, W) \), where \( x \) is the input and \( W \) denotes the model parameters, NTK approximates the output using a first-order Taylor expansion around the initial weights \( W_0 \):
\begin{align}
\label{NTK_def}
    f(x, W) \approx f(x, W_0) + \nabla f(x, W_0)^\intercal (W - W_0),
\end{align}
where \( f(x, W_0) \) is the network output at initialization, \( \nabla f(x, W_0) \) is the gradient of the output with respect to the weights at \( W_0 \), and \( (W - W_0) \) represents the parameter update during training.
Eq.~\ref{NTK_def} implies that the neural network's behavior can be linearly approximated in weight space.

In FL settings, this linearization enables the disentanglement of clean and backdoor updates, as their respective gradients often exhibit orthogonal directions in the parameter space.

\subsection{Model-Agnostic Meta-Learning}
Model-Agnostic Meta-Learning (MAML)~\cite{finnModelAgnosticMetaLearningFast2017} aims at learning optimal initialization of model weights leveraging experience from related tasks, such that the learned initial weights can quickly adapt to new tasks with minimal training data:
\begin{align}
    &\min_{W} \mathbb{E}_{\mathcal{T}_i \sim p(\mathcal{T})} \mathcal{L}_{\mathcal{T}_i}({W}'_i)
    \label{eq:maml_objective1} ,\\
    \mathrm{where} \ \ & W'_i = W - \alpha\nabla_{W}\mathcal{L}_{\mathcal{T}_i}(W).
    \label{eq:maml_objective2}
\end{align}
Here, \( W \) is the initial global model parameters shared across tasks (i.e., meta-initialization), \( \mathcal{T}_i \) indicates a task sampled from the task distribution \( p(\mathcal{T}) \),  \( \mathcal{L}_{\mathcal{T}_i}(\cdot) \) is the loss function corresponding to task $\mathcal{T}_i$, $\alpha$ is the learning rate and \( W'_i \) is the adapted parameters after one gradient descent step on task \( \mathcal{T}_i \).

Eq.~\ref{eq:maml_objective1} and~\ref{eq:maml_objective2} indicate a bi-level gradient update process.
Specifically, Eq.~\ref{eq:maml_objective2} performs a standard gradient descent step, where the global model parameters \( W \) are adapted to task \( \mathcal{T}_i \), resulting in task-specific parameters \( W'_i \).
To find the optimal \( W \) that minimizes Eq.~\ref{eq:maml_objective1}, the global model parameters are updated using meta-gradients derived by substituting Eq.~\ref{eq:maml_objective2} into Eq.~\ref{eq:maml_objective1}:
\begin{align}
    W \leftarrow W - \beta \nabla_{W} \mathbb{E}_{\mathcal{T}_i \sim p(\mathcal{T})} \mathcal{L}_{\mathcal{T}_i}(W'_i),
    \label{eq:maml_meta_update}
\end{align}
where \( \beta \) denotes the meta-level learning rate.

Notably, the norm of the meta-gradient across tasks provides a quantitative measure of the importance of parameters in \( W \) with respect to task-specific adaptation. 
This importance can be formulated as
\begin{align}
    \mathbb{I}_{\text{MAML}} \propto \left\| \nabla_{W} \mathbb{E}_{\mathcal{T}_i \sim p(\mathcal{T})} \mathcal{L}_{\mathcal{T}_i}(W'_i) \right\|_F,
    \label{eq:maml_importance}
\end{align}
where \( \|\cdot\|_F \) denotes the Frobenius norm.
In this work, we leverage an approximate variant of this property to identify network layers that are most critical across tasks, as parameters with higher importance scores play a more significant role in cross-task adaption.

\section{Threat Model}
In this section, we describe the threat model of backdoor attacks in FL, outlining the goals and capabilities of both adversarial clients and the central server.

\subsection{Adversary's Perspective}
Following the standard backdoor attack setting~\cite{bagdasaryanHowBackdoorFederated2020}, the primary goal of adversarial clients is to inject a backdoor into the global model while preserving its performance on the main task. Specifically, the attacker seeks to cause the global model to misclassify inputs containing specific triggers (i.e., backdoor samples) into a target class of their choice, while ensuring the model maintains high accuracy on benign inputs.
We assume the attacker controls a small fraction of participating clients (typically fewer than 20\%). These malicious clients have full control over their local training processes, including modifying their local datasets, altering training procedures, and manipulating model updates before submission to the central server~\cite{zhuADFLDefendingBackdoor2023}.
Under a more practical and stronger adversarial model, the attacker may coordinate multiple clients to execute distributed, collusive attacks, e.g., by setting decoy clients or spreading trigger patterns across different updates. A secondary objective is to evade server-side detection mechanisms, making the backdoor as stealthy and robust as possible.

\subsection{Server's Perspective}

The central server is responsible for aggregating client updates and defending against backdoor attacks while maintaining model utility. Although the server has full visibility into submitted model updates, it cannot access any client's local data due to privacy constraints intrinsic to FL.
The server maintains a small, clean evaluation dataset mirroring the clients' data distribution to evaluate the global model performance, which is a standard setup in FL scenarios~\cite{caoFLTrustByzantinerobustFederated2020, zhangFLTracerAccuratePoisoning2024}. It can also deploy various defense mechanisms during the aggregation process, such as analyzing gradients, parameter deviations, or output behavior on diagnostic samples. However, the server must balance detection effectiveness with computational efficiency to ensure scalability in practical FL deployments.

\begin{figure*}[htbp]
    \centering
    \includegraphics[width=1.0\textwidth]{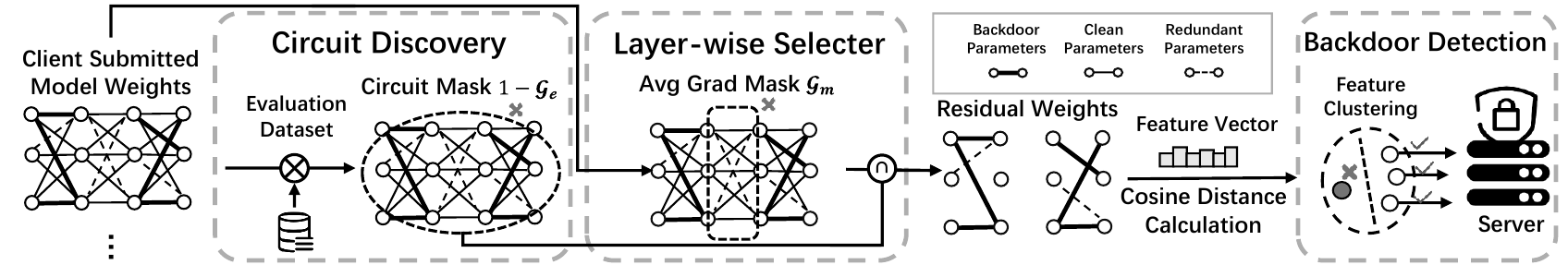}
    \caption{\textbf{Overview of the proposed \sys{} framework.} After receiving client-submitted model updates, the server computes (1) a circuit mask via circuit discovery (Sec.~\ref{sec:circuit}) and (2) gradient masks using a layer-wise selector (Sec.~\ref{sec:layerselector}) to prune the network. It then uses the residual weights as features to cluster clients and filter out attackers for backdoor detection (Sec.~\ref{sec:backdoor detection}).}
    \label{fig:overview}
\end{figure*}

\section{Methodology}

In this section, we first formalize \sys by introducing the neural circuit discovery mechanism (Sec.~\ref{sec:circuit}) and the average gradient-based layer selector (Sec.~\ref{sec:layerselector}). 
Then, we leverage a Neural Tangent Kernel (NTK)–based analysis to provide a theoretical basis for \sys (Sec.~\ref{sec:NTK}). 
Finally, we demonstrate the lightweight nature of \sys~\ref{sec:overhead}. 
The overview of \sys is illustrated in Fig.~\ref{fig:overview}.

\subsection{Circuit Discovery-based Parameter Pruning}
\label{sec:circuit}
To isolate backdoor components from client-submitted model weights, \sys first employs circuit discovery techniques to prune parameters associated with the main (benign) task.
Inspired by the task-incremental learning paradigm in Continual Learning (CL)~\cite{keSubnetworkDiscoverySoftmasking2023}, we treat each client's training process in the FL setting as a distinct task.
This approach operates under the assumption that clean and backdoor tasks activate distinct parameters within the neural network~\cite{zhangExploringOrthogonalityLinearity2024}, a concept we further analyze in Section~\ref{sec:NTK}.

Upon receiving a client-submitted model weight $W$, \sys estimates the importance of each parameter using circuit discovery techniques by computing Indirect Effect (IE) scores.
Given an axillary evaluation dataset $X_e$ consisting of a task set $\mathcal{T} = \{\mathcal{T}_1, \mathcal{T}_2, \ldots, \mathcal{T}_K\}$ with $K$ labels held by the server, \sys quantifies a parameter $a$'s relative effect in each task to a null baseline (i.e., a zero activation state) as
\begin{align}
    \widehat{\text{IE}}(a, \mathcal{T}_i) &= \mathbb{E}_{x \sim \mathcal{T}_i}[f(x; a)] - \mathbb{E}_{x \sim \varnothing}[f(x; a)] 
    \notag \\
    &= \mathbb{E}_{x \sim \mathcal{T}_i}[f(x; a)],
\end{align}
where $\varnothing$ denotes a baseline with zero activations across all network components.

\sys then computes parameter importance over the full model weights $W$ by aggregating task-wise gradient information as
\begin{align}
    S_e &= S_{\text{init}} - \sum_{i=1}^K  \widehat{\text{IE}}(W, \mathcal{T}_i) = S_{\text{init}} - \eta \nabla f(X_e, W)
    \notag \\
    &= S_{\text{init}} - \eta \left( \phi_t(X_e) \phi_t(X_e)^\intercal \right)^{-1} \phi_t(X_e) \tilde{Y}_e,
\end{align}
where $S_{\text{init}}$ is a randomly initialized Gaussian mask, $\eta$ is a learning rate, $\phi_t(\cdot)$ represents the intermediate layer features at step $t$, and $\tilde{Y}_e$ is the label.
The binary gating mask $\mathcal{G}_e$ is then defined as
\begin{align}
    \mathcal{G}_e := \mathbbm{1}_{\tau}(S_e),
    \label{eq:ge}
\end{align}
where $\mathbbm{1}_{\tau}$ is an indicator function applying threshold $\tau$ to generate a binary mask. 

With the gating mask $\mathcal{G}_e$, \sys prunes the main task-specific parameters $W^{(\mathcal{G}_e)}$ and retains the residual components:
\begin{align}
    \widetilde{W} = W - W^{(\mathcal{G}_e)} = W \odot (1 - \mathcal{G}_e),
    \label{eq:residual}
\end{align}
where $\odot$ denotes element-wise multiplication.

This pruning reduces the detection scope from the full parameter space $\mathbb{R}^{|\text{W}|}$ to a much smaller residual subspace $\mathbb{R}^{|\widetilde{W}|}$ with $|\widetilde{W}| \ll |\text{W}|$.
In this space, clean models tend to exhibit near-zero activations, while backdoor models retain distinct trigger-responsive patterns, thereby enabling fine-grained backdoor detection.

Notably, the pruning process requires only a single backward pass, enabling efficient application to each client-submitted model at every aggregation round. This ensures timely detection with minimal computational overhead (inference-level), allowing \sys to effectively respond to adaptive attack strategies.

\subsection{Average Gradient-based Layer Selection}
\label{sec:layerselector}
Due to the presence of redundant parameters that contribute neither to the main task nor the backdoor task, the model weights $W$ may still carry substantial noise across different network layers. This makes backdoor detection less precise, particularly in deep networks. 
To mitigate this issue, \sys employs an average gradient-based layer selector inspired by meta-gradient computations in Model-Agnostic Meta-Learning (MAML)~\cite{finnModelAgnosticMetaLearningFast2017, zhuangBackdoorFederatedLearning2024}. This selector identifies the most critical layers within \( W \) that are essential for adapting to client-specific tasks, while pruning task-irrelevant parameters to suppress noise and improve detection accuracy.

Specifically, in the FL setting, we treat training at client $i$ as a distinct task \( \mathcal{T}_i \). The local weight update at client \( i \) during a FL round can be expressed as
\begin{align}
    \Delta W_i^{} = W_i - W = -\eta \nabla_{W} \mathcal{L}_{\mathcal{T}_i}(W),
    \label{eq:fed_delta}
\end{align}
where \( \eta \) is the learning rate, and \( \mathcal{L}_{\mathcal{T}_i} \) is the local loss function associated with task \( \mathcal{T}_i \).
However, in FL, the server does not have access to backdoor data and thus cannot directly compute the meta-gradients in Eq.~\ref{eq:maml_importance}. 
To address this, we approximate the meta-gradient using the average gradient across all participating clients:
\begin{align}
    \bar{\Delta W^{(l)}} = -\frac{\eta}{N} \sum_{i=1}^N \nabla_{W} \mathcal{L}_{\mathcal{T}_i}(W) = \frac{1}{N} \sum_{i=1}^N \Delta W_i,
    \label{eq:avg_delta}
\end{align}
which allows us to define an approximate layer-wise importance measure as
\begin{align}
    \mathbb{I}^{}_{\text{Fed}} &\propto \left\| \nabla_{W} \sum_{i=1}^N \mathcal{L}_{\mathcal{T}_i}\left(W - \eta \nabla_{W} \mathcal{L}_{\mathcal{T}_i}(W)\right) \right\|_F, \nonumber \\
    &\approx \left\| \frac{1}{N} \sum_{i=1}^N \mathcal{L}_{\mathcal{T}_i}\left(W - \Delta W_i\right) \right\|_F.
    \label{eq:fed_importance}
\end{align}

Based on Eq.~\ref{eq:fed_importance}, we obtain a layer-wise gating $\mathcal{G}_m^{(l)} $ by computing the normalized importance score for each layer \( l \) as
\begin{align}
    \mathcal{G}_m^{(l)} 
    &= \sigma\left(L \cdot \frac{\left\| \frac{1}{N} \sum_{i=1}^N \mathcal{L}_{\mathcal{T}_i}(W^{(l)} - \Delta W_i^{(l)}) \right\|_F}{\sum_{k=1}^{L} \left\| \frac{1}{N} \sum_{i=1}^N \mathcal{L}_{\mathcal{T}_i}(W^{(k)} - \Delta W_i^{(k)}) \right\|_F} \right) \notag \\
    &\approx \sigma\left( L \cdot \frac{ \left\| \bar{W}^{(l)} - \sum_{i=1}^{N} \Delta W_i^{(l)} \right\|_F }{ \sum_{k=1}^{L} \left\| \bar{\Delta W^{(k)}} \right\|_F } \right),
    \label{eq:gm}
\end{align}
where \( \sigma(\cdot) \) is the sigmoid function, \( L \) is the total number of layers (used for scaling), and the denominator ensures normalization across layers. 

\subsection{Backdoor Detection}
\label{sec:backdoor detection}
By combining layer-wise gate $\mathcal{G}_m^{(l)}$ from Eq.~\ref{eq:gm} with element-wise gate $\mathcal{G}_e$ from Eq.~\ref{eq:ge}, the residual component relevant to the backdoor is therefore computed as
\begin{align}
    \widetilde{W} &= \left( W^{(1)} - W^{(1)} \odot \mathcal{G}_e^{(1)} \odot \mathcal{G}_m^{(1)} \right) \circ \cdots
    \notag \\
    & \qquad \circ \left( W^{(l)} - W^{(l)} \odot \mathcal{G}_e^{(l)} \odot \mathcal{G}_m^{(l)} \right),
    \label{eq:mask}
\end{align}
where $l$ denotes layer depth and $\circ$ represents layer concatenation, $\odot$ denotes Hadamard product.
Eq.~\ref{eq:mask} formalizes a dual-level sparse gating mechanism: the layer-wise gate $\mathcal{G}_m^{(l)}$ selects layers based on task relevance, while the intra-layer gate $\mathcal{G}_e^{(l)}$ performs fine-grained neuron pruning within the selected layers. 
The masked weights, representing residual subnetwork components, are flattened into feature vectors that encapsulate critical updates irrelevant to main tasks, potentially revealing malicious behavior.

With the feature vectors representing the client-submitted model weights, \sys adopts a Top-$s$ exclusion strategy inspired by Byzantine-resilient aggregation methods~\cite{shejwalkarManipulatingByzantineOptimizing2021} to robustly filter out malicious updates. 
Specifically, it computes pairwise distances between clients' feature vectors and exclude the $s$ most anomalous updates, where $s$ denotes the robustness threshold against potentially malicious participants.
The complete algorithm is presented in Algorithm.~\ref{alg:main}.

\begin{algorithm}[htbp]
    \caption{Circuit-based Backdoor Detection}\label{alg:main}
    \begin{algorithmic}[1]
        \STATE \textbf{Input:} Model update list $[W]$, Global model weight $W_t$ at round $t$, Evaluation dataset $X_e$, robustness budget $s$
        \STATE \textbf{Output:} Malicious index $\mathcal{I}$
        \vspace{0.5em}
        \STATE Initialize Circuit mask list $[\mathcal{G}_e] = []$
        \STATE Model Delta list $[\Delta W] = [W] - W_t$
        \STATE ML mask list $[\mathcal{G}_m] = stack([\sigma(\Delta W)])$ with Eq.~\ref{eq:gm}
        \vspace{0.5em}
        \FOR{each model update $W_i$ in $[W]$}
            \STATE Initialize aggregated circuit mask $\mathcal{G}_{e,i} = \mathbf{0}$ (same shape as $W_i$)
            \FOR{each unique label $c$ in $X_e$}
                \STATE Get samples $X_{e,c} = \{x \in X_e : y = c\}$ for task $c$
                \STATE Compute task-specific circuit mask $\mathcal{G}_{c} = \mathbbm{1}(S_{\text{init}} - \eta \nabla f(X_{e,c}, W_i))$ with Eq.~\ref{eq:ge}
                \STATE Element-wise aggregate: $\mathcal{G}_{e,i} = \mathcal{G}_{e,i} + \mathcal{G}_{c}$
            \ENDFOR
            \STATE Add circuit mask to list: $[\mathcal{G}_e].append(\mathcal{G}_{e,i})$
        \ENDFOR
        \vspace{0.5em}
        \STATE Compute masked model weights $[\widetilde{W}]$ where $\widetilde{W}_i = W_i \odot \mathcal{G}_{e,i}$ with Eq.~\ref{eq:mask}
        \STATE Calculate cosine distance matrix $M$ on $[\widetilde{W}]$ with Eq.~\ref{eq:dcos} 
        \STATE Get the top-$s$ indices from $M$ as $\mathcal{I}$
    \end{algorithmic}
\end{algorithm}

\subsection{Effectiveness of \sys}
\label{sec:NTK}
The effectiveness of the pruning strategy employed by \sys is based upon the assumption that clean and backdoor tasks activate distinct pathways within the neural network, where the pathways share no common parameters. In this section, we justify this assumption via using a Neural Tangent Kernel (NTK)-based method. 

Let $W_t$ denote the global model at the $t$-th aggregation round in the FL setting. 
By substituting Eq.~\ref{NTK_def} into the squared error optimization objective of a neural network function $f$, the updated weights $W'$ can be approximated as
\begin{align}
    W' &= \mathop{\arg\min}\limits_{W \in \mathbb{R}^d} \left\Vert f(X,W) - Y \right\Vert_2^2 \notag \\
       &\approx \mathop{\arg\min}\limits_{W \in \mathbb{R}^d} \left\Vert f(X, W_t) + \nabla f(X, W_t)^\intercal (W - W_t) - Y \right\Vert_2^2.
    \label{eq:ntk0}
\end{align}
The gradient $\nabla f(X, W_t)$ can be represented in a kernel form as
\begin{align}
    \nabla f(X, W_t) = \phi(X) = [\phi(x_{1}), \phi(x_{2}), ..., \phi(x_{n})], \notag
\end{align}
where each $\phi(x_i) = \nabla f(x_i, W_t)$ is the NTK feature map of sample $x_i$ at round $t$.
Substituting this into Eq.~\ref{eq:ntk0}, we obtain the equivalent kernel regression formulation:
\begin{align}
    W^* = \mathop{\arg\min}\limits_{W \in \mathbb{R}^d} \left\Vert \phi(X)^\intercal (W - W_t) - \tilde{Y}_{t} \right\Vert_2^2,
    \label{eq:ntk}
\end{align}
where $\tilde{Y}_{t} = Y - f(X, W_t)$ denotes the residual prediction error at $W_t$.

Letting $\Delta W = W' - W_t$, and expanding the squared norm in Eq.~\ref{eq:ntk}, we have:
\begin{align}
    &\left(\phi(X)^\intercal \Delta W - \tilde{Y}_{t}\right)^\intercal \left(\phi(X)^\intercal \Delta W - \tilde{Y}_{t}\right) \notag \\
    &= \Delta W^\intercal \phi(X) \phi(X)^\intercal \Delta W - 2\Delta W^\intercal \phi(X) \tilde{Y}_{t} + \tilde{Y}_{t}^\intercal \tilde{Y}_{t}.
    \label{eq:ntk2}
\end{align}
To find the optimal update $\Delta W^*$ that minimizes Eq.~\ref{eq:ntk2}, we take the gradient with respect to $\Delta W$ and set it to zero:
\begin{align}
    \nabla_{\Delta W} = 2\phi(X) \phi(X)^\intercal \Delta W - 2\phi(X) \tilde{Y}_{t} = 0.
\end{align}
Assuming that $\phi(X)$ has full row-rank, the closed-form solution to the linear system is:
\begin{align}
    \phi(X) \phi(X)^\intercal \Delta W^* = \phi(X) \tilde{Y}_{t},
\end{align}
which yields:
\begin{align}
    \Delta W^* &= \left(\phi(X) \phi(X)^\intercal\right)^{-1} \phi(X) \tilde{Y}_{t}, \nonumber \\
    &\triangleq W^* - W_t.
    \label{eq:ntk3}
\end{align}
When training on clean data $X_c$ and backdoor data $X_b$, the corresponding closed-form weight updates relative to the current model weights $W_t$ can thus be expressed as
\begin{align}
    \Delta  W^*_c &= \left( \phi_t(X_c) \phi_t(X_c)^\top \right)^{-1} \phi_t(X_c) \tilde{Y}_{c,t}, \nonumber \\
    \Delta W^*_b &= \left( \phi_t(X_b) \phi_t(X_b)^\top \right)^{-1} \phi_t(X_b) \tilde{Y}_{b,t}.
    \label{eq:weight-updates}
\end{align}
These expressions represent the clean and backdoor weight updates in kernel space and provide the analytical foundation for the subsequent analysis about orthogonality.

Given a global model $W_t$ distributed by the server at round $t$, the cosine similarity between the weight updates computed by benign clients with clean data $X_c$ and malicious clients with backdoor data $X_b$ for the next round, i.e., $\Delta W^*_c$ and $\Delta W^*_b$, can be expanded as
\begin{align} 
    &d_{\text{cos}}(\Delta W^*_c, \Delta W^*_b) 
    = \frac{\left\langle \Delta W^*_c, \Delta W^*_b \right\rangle}
    {\left\Vert \Delta W^*_c \right\Vert \cdot \left\Vert \Delta W^*_b \right\Vert} 
    \notag \\
    &= \frac{1}{\gamma} \tilde{Y}_{c,t}^\intercal \phi_t(X_c)^\intercal \left( \phi_t(X_c) \phi_t(X_c)^\intercal \right)^{-1} \nonumber\\
    &\qquad \qquad \left( \phi_t(X_b) \phi_t(X_b)^\intercal \right)^{-1} \phi_t(X_b) \tilde{Y}_{b,t}
    \notag \\
    &= \frac{1}{\gamma} \tilde{Y}_{c,t}^\intercal \left( \phi_t(X_c) \phi_t(X_c)^\intercal \right)^{-1} \phi_t(X_c)
   \notag \\
    &\qquad \qquad \phi_t(X_b)^\intercal \left( \phi_t(X_b) \phi_t(X_b)^\intercal \right)^{-1} \tilde{Y}_{b,t}
    \notag \\
    &= \frac{1}{\gamma} \tilde{Y}_{c,t}^\intercal \left( \phi_t(X_b) \phi_t(X_c)^\intercal \right)^{-1} \tilde{Y}_{b,t}
    \label{eq:dcos}
\end{align}

In Eq.~\ref{eq:dcos}, $\phi_t(X_c)$ and $\phi_t(X_b)$ represent the gradients of $f$ with respect to $W_t$, evaluated on clean and backdoor data respectively. These quantities indicate the weight update directions for benign and malicious clients. 
A large body of prior work on backdoor attacks~\cite{wangOrthogonalSubspaceLearning2023,zhangExploringOrthogonalityLinearity2024,leeSimpleUnifiedFramework2018} has demonstrated that 
the weight update directions must remain independent; otherwise, the clean task will overwrite backdoor-specific parameters, thereby compromising the persistence of the backdoor functionality during training. 
This implies that the inner product $\phi_t(X_b) \phi_t(X_c)^\intercal \approx 0$, which directly leads to $d_{\text{cos}}(\Delta W_b^*, \Delta W_c^*) \approx 0$. 
In other words, the weight updates associated with backdoor task adaptation are orthogonal to those associated with the clean task.

\begin{figure}[ht]
    \centering
    \includegraphics[width=0.48\textwidth]{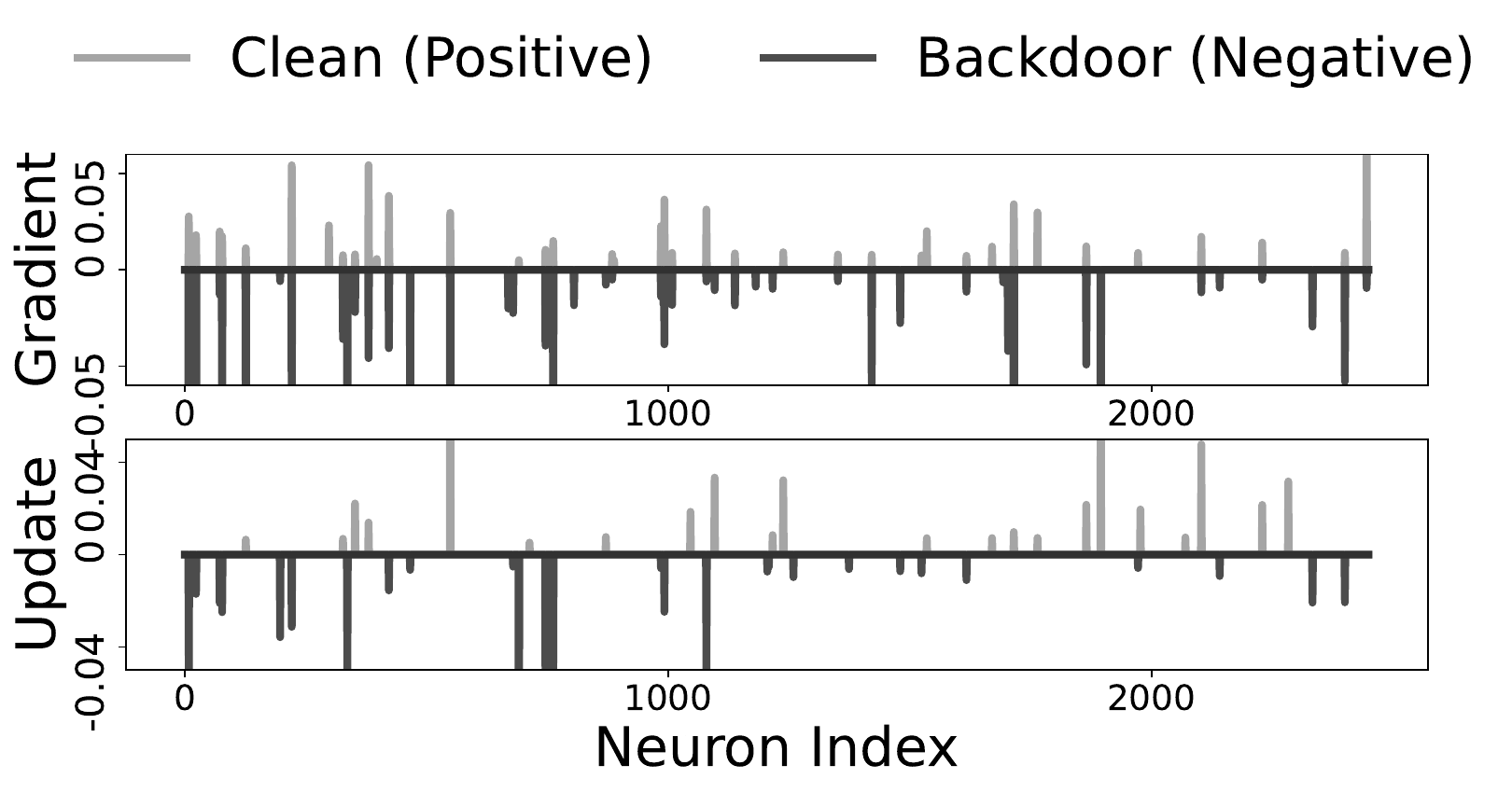}
    \caption{Gradient and weight update difference between backdoor and clean model. The average cosine similarity between backdoor and clean ones are -0.012 and -0.014 separately.}
    \label{fig:graddiff}
\end{figure}

To further validate the orthogonality between \( \phi_t(X_b) \) and \( \phi_t(X_c) \), as well as between the corresponding weight updates \( \Delta W_b^* \) and \( \Delta W_c^* \), we collect a large number of gradient and model update samples from our experiments and compute the cosine similarity between them. 
The resulting average cosine similarities are \(-0.012\) and \(-0.014\), respectively, indicating near-orthogonal behavior.
Figure~\ref{fig:graddiff} visualizes the magnitudes of gradients and weight updates from a representative pair of backdoor and clean model weights. 
In the figure, bars above the horizontal axis correspond to the clean weight, while bars below represent backdoor weight.
As shown, the gradients associated with backdoor task adaptation are located at different parameter indices than those of the clean task.
A similar pattern is observed in the weight updates, providing empirical evidence for the orthogonality between \( \Delta W_b^* \) and \( \Delta W_c^* \).

Leveraging the orthogonality between \( \Delta W_b^* \) and \( \Delta W_c^* \), the pruning strategy employed by \sys retains backdoor-specific parameters from each client-submitted model at every aggregation round.
This mechanism enables the system to capture newly emerging backdoor patterns, facilitating accurate and adaptive backdoor detection.

\subsection{Computational Overhead}
\label{sec:overhead}

Despite its effectiveness, the computational overhead of \sys is low. 
The primary computational overhead comes from: (1) circuit discovery, (2) layer-wise selection per client, and (3) pairwise NTK distance computation across clients.
For circuit discovery, \sys requires each client to perform inference on $n$ few-shot samples (depending on the evaluation dataset size) across $K$ classes, resulting in a computational complexity of $\mathcal{O}(K \cdot n \cdot |W|)$ per client, where $|W|$ denotes the number of model parameters.
For layer-wise selection, which depends on the parameter size and is executed once per communication round, the cost is $\mathcal{O}(|\tilde{W}|)$ per client.
For pairwise NTK distance computation among clients, the overhead is $\mathcal{O}(N^2 \cdot |\tilde{W}|)$, where $N$ is the number of participating clients and $|\tilde{W}|$ represents the size of the NTK embedding. Notably, in our experiments, $N$ is up to 40 and $|\tilde{W}|$ typically accounts for only 10\% of $|W|$.
Therefore, the total computational complexity per communication round can be expressed as
\begin{equation}
\mathcal{O}(N^2 \cdot |\tilde{W}| + K \cdot N \cdot n \cdot |W|).
\end{equation}

Since the dominant term is proportional to the model size $|W|$, we conclude that the computational overhead of \sys is comparable to performing an additional validation step (inference level) during training, making it lightweight in practice.

\section{Experiments}

\begin{table*}[h]
  \belowrulesep=0pt
  \aboverulesep=0pt
  \centering
  \caption{Detection accuracy with Circuit searching under different attack strategy and model-dataset setting. 
  }
      \setlength{\tabcolsep}{5pt}
        \renewcommand{\arraystretch}{0.8}
  \setlength{\extrarowheight}{-2pt}
  \addtolength{\jot}{-2pt}
    \begin{tabular}{c|c|cc|cc|cc|cc|cc|cc|cc}
    \toprule
    \multirow{4}[6]{*}{Attack} & Portion,  & \multicolumn{4}{c|}{Lenet}    & \multicolumn{4}{c|}{VGG16}    & \multicolumn{4}{c}{RESNET20}  & \multicolumn{2}{c}{ViTtiny} \\
\cmidrule{3-16}          & Clients & \multicolumn{2}{c|}{MNIST} & \multicolumn{2}{c|}{FMNIST} & \multicolumn{2}{c|}{CIFAR10} & \multicolumn{2}{c|}{GTSRB} & \multicolumn{2}{c|}{GTSRB} & \multicolumn{2}{c|}{CIFAR100} & \multicolumn{2}{c}{CIFAR10} \\
\cmidrule{2-16}          & Mask  & C{\scriptsize +}AG   & C     & C{\scriptsize +}AG   & C     & C{\scriptsize +}AG   & C     & C{\scriptsize +}AG   & C     & C{\scriptsize +}AG   & C     & C{\scriptsize +}AG   & C     & C{\scriptsize +}AG   & C \\
          & Params(\%) & 18    & 42    & 22    & 41    & 10    & 39    & 11    & 42    & 5     & 33    & 5     & 33    & 12    & 21 \\
    \midrule
    \multirow{3}[2]{*}{Pattern} & 10\%, 20 & 100   & 75.61  & 99.42  & 87.21  & 91.46  & 12.63  & 100   & 25.00  & 92.39  & 58.89  & 100   & 100   & 96.37  & 100 \\
          & 10\%, 40 & 91.89  & 76.67  & 100   & 77.44  & 100  & 46.67  & 95.66  & 10.00  & 85.72  & 57.22  & 97.60  & 100   & 75.77  & 72.22  \\
          & 15\%, 20 & 100   & 40.00  & 92.59  & 82.81  & 97.78  & 41.25  & 100   & 25.00  & 85.47  & 34.81  & 97.62  & 99.44  & 84.12  & 84.44  \\
    \midrule
    \multirow{3}[2]{*}{Noise} & 10\%, 20 & 91.58  & 67.50  & 96.53  & 78.09  & 99.47  & 65.56  & 71.66  & 100   & 88.52  & 80.00  & 100   & 100   & 77.45  & 91.11  \\
          & 10\%, 40 & 91.58  & 55.00  & 93.12  & 82.51  & 98.62  & 50.00  & 82.50  & 98.52  & 84.66  & 27.22  & 98.36  & 100   & 87.51  & 90.56  \\
          & 15\%, 20 & 89.86  & 60.00  & 91.51  & 73.66  & 100   & 95.56  & 76.79  & 24.52  & 91.18  & 52.59  & 99.59  & 100   & 70.29  & 93.33  \\
    \midrule
    \multirow{3}[2]{*}{DBA} & 10\%, 20 & 98.92  & 77.50  & 99.47  & 62.50  & 97.87  & 50.00  & 98.78  & 93.75  & 90.00  & 98.89  & 99.47  & 100   & 98.39  & 70.00  \\
          & 10\%, 40 & 92.59  & 41.67  & 96.95  & 68.33  & 96.28  & 24.44  & 87.90  & 3.70  & 91.17  & 34.44  & 93.74  & 100   & 94.03  & 60.94  \\
          & 15\%, 20 & 92.03  & 48.75  & 97.67  & 67.50  & 100   & 32.59  & 79.02  & 17.82  & 92.33  & 79.82  & 97.69  & 78.49  & 93.28  & 100 \\
    \midrule
    \multirow{3}[2]{*}{DARK} & 10\%, 20 & 98.94  & 2.50  & 95.18  & 70.00  & 96.26  & 39.76  & 100   & 50.00  & 81.94  & 71.11  & 93.65  & 100   & 65.76  & 6.25  \\
          & 10\%, 40 & 95.49  & 55.00  & 94.83  & 10.56  & 95.28  & 89.21  & 100   & 33.33  & 93.27  & 28.33  & 100   & 79.44  & 77.62  & 35.56  \\
          & 15\%, 20 & 95.44  & 92.50  & 93.94  & 53.33  & 94.83  & 58.92  & 95.21  & 45.12  & 88.17  & 19.44  & 97.75  & 100   & 73.37  & 65.93  \\
    \midrule
    \multirow{3}[2]{*}{3DFed} & 10\%, 20 & 88.89  & 94.74  & 97.89  & 95.77  & 100   & 6.67  & 94.74  & 46.88  & 94.20  & 48.89  & 92.71  & 15.56  & 97.33  & 91.11  \\
          & 10\%, 40 & 91.22  & 96.05  & 98.62  & 94.94  & 93.18  & 90.00  & 73.61  & 6.67  & 90.68  & 30.56  & 96.82  & 100  & 80.57  & 72.51  \\
          & 15\%, 20 & 90.24  & 99.64  & 97.67  & 97.58  & 100   & 71.85  & 89.91  & 37.90  & 82.55  & 45.24  & 93.74  & 100   & 99.16  & 69.23  \\
    \midrule
    \multirow{3}[2]{*}{IBA} & 10\%, 20 & -     & -     & -     & -     & 100   & 60.00  & 99.47  & 66.67  & 100   & 73.59  & 99.47  & 54.06  & 89.53  & 2.22  \\
          & 10\%, 40 & -     & -     & -     & -     & 94.75  & 82.91  & 95.53  & 72.91  & 83.89  & 25.61  & 98.25  & 15.72  & 94.23  & 50.00  \\
          & 15\%, 20 & -     & -     & -     & -     & 96.28  & 23.70  & 74.27  & 29.00  & 92.86  & 92.11  & 97.34  & 72.88  & 84.98  & 33.33  \\
    \midrule
    \multirow{3}[2]{*}{EDGE} & 10\%, 20 & -     & -     & -     & -     & 99.47  & 47.24  & -     & -     & -     & -     & -     & -     & 99.47  & 33.33  \\
          & 10\%, 40 & -     & -     & -     & -     & 95.44  & 29.75  & -     & -     & -     & -     & -     & -     & 74.36  & 27.51  \\
          & 15\%, 20 & -     & -     & -     & -     & 90.19  & 57.44  & -     & -     & -     & -     & -     & -     & 83.92  & 41.00  \\
    \midrule
    Average & -     & 93.91  & 65.54  & 96.36  & 73.48  & 97.01  & 51.25  & 89.72  & 43.71  & 89.39  & 53.27  & 97.43  & 84.20  & 85.60  & 61.46  \\
    \bottomrule
    \end{tabular}%
  \label{tab:acc}%
\end{table*}%

\begin{table*}[htbp]
  \centering
  \caption{Baseline attack and defense metric comparison with attack success rate and main task accuracy (\textbf{BOLD} for best).}
  \belowrulesep=0pt
  \aboverulesep=0pt
  \renewcommand{\arraystretch}{0.85}
  \setlength{\extrarowheight}{-2pt}
  \addtolength{\jot}{-2pt}
    \begin{tabular}{c|c|cc|cc|cc|cc|cc|cc}
    \toprule
    \multirow{2}[4]{*}{Model/Dataset} & Defense & \multicolumn{2}{c|}{Nodefense} & \multicolumn{2}{c|}{\sys (OURS)} & \multicolumn{2}{c|}{KRUM} & \multicolumn{2}{c|}{RLR} & \multicolumn{2}{c|}{FLTracer} & \multicolumn{2}{c}{FLAME} \\
\cmidrule{2-14}          & Attack & ASR   & MTA   & ASR   & MTA   & ASR   & MTA   & ASR   & MTA   & ASR   & MTA   & ASR   & MTA \\
    \midrule
    \multirow{5}[2]{*}{Lenet/MNIST} & Pattern & 79.6  & 98.4  & \textbf{0.22}{\tiny~(-0.12)} & 98.25 & 0.55  & 95.26 & 37.95 & 97.92 & 1.48  & 98.34 & 0.34  & 97.72 \\
          & Noise & 38.16 & 98.55 & \textbf{0.23}{\tiny~(-0.3)} & 98.73 & 32.11 & 98.52 & 0.78  & 98.52 & 24.77 & 98.21 & 0.53  & 98.24 \\
          & DBA   & 78.75 & 98.06 & 1.29{\tiny~(+0.72)} & 98.47 & \textbf{0.57}  & 92.70 & 56.35 & 98.56 & 9.71  & 98.18 & 1.49  & 98.07 \\
          & DARK  & 39.35 & 98.35 & \textbf{0.19}{\tiny~(-0.12)} & 98.43 & 3.63  & 92.97 & 15.06 & 98.38 & 0.54  & 98.10 & 0.31  & 98.22 \\
          & 3DFed & 38.82 & 98.33 & \textbf{1.56}{\tiny~(1.34)} & 98.31 & 0.84  & 94.76 & 70.26 & 98.32 & 11.76 & 98.34 & 0.22  & 98.28 \\
    \midrule
    \multirow{5}[2]{*}{Lenet/FMNIST} & Pattern & 60.97 & 88.63 & 1.91{\tiny~(+1.48)} & 87.60 & \textbf{0.55}  & 83.72 & 82.45 & 88.50 & 12.72 & 88.84 & 0.43  & 87.32 \\
          & Noise & 45.71 & 88.78 & \textbf{0.73}{\tiny~(-0.19)} & 88.39 & 36.74 & 88.69 & 2.27  & 87.90 & 34.05 & 87.48 & 0.92  & 86.40 \\
          & DBA   & 67.45 & 88.95 & \textbf{0.37}{\tiny~(-1.13)} & 85.45 & 5.96  & 84.84 & 39.60 & 88.85 & 35.79 & 88.27 & 1.50  & 87.48 \\
          & DARK  & 43.4  & 89.22 & 2.01{\tiny~(+0.32)} & 88.35 & \textbf{1.69}  & 82.42 & 5.57  & 87.86 & 97.29 & 86.09 & 1.92  & 84.73 \\
          & 3DFed & 73.47 & 88.54 & \textbf{0.68}{\tiny~(-0.03)} & 87.02 & 0.71  & 84.82 & 12.57 & 87.88 & 10.18 & 88.37 & 0.79  & 88.32 \\
    \midrule
    \multirow{7}[2]{*}{VGG/CIFAR10} & Pattern & 97.93 & 77.62 & \textbf{1.36}{\tiny~(-2.11)} & 78.45 & 92.36 & 77.85 & 97.17 & 78.78 & 93.01 & 82.73 & 3.47  & 78.41 \\
          & Noise & 68.82 & 82.16 & \textbf{1.71}{\tiny~(-43.3)} & 82.92 & 70.34 & 83.04 & 45.01 & 80.72 & 62.67 & 81.95 & 57.60 & 78.65 \\
          & DBA   & 52.12 & 79.11 & \textbf{1.26}{\tiny~(-6.7)} & 80.51 & 23.04 & 79.18 & 56.76 & 78.35 & 35.61 & 78.73 & 7.96  & 79.78 \\
          & DARK  & 55.48 & 72.42 & 0.79{\tiny~(+0.41)} & 77.36 & 80.80 & 82.14 & 89.55 & 79.42 & 67.22 & 74.48 & \textbf{0.38}  & 79.42 \\
          & 3DFed & 98.23 & 78.81 & \textbf{0.57}{\tiny~(-52.02)} & 78.80 & 52.59 & 78.40 & 97.69 & 78.57 & 56.44 & 78.42 & 61.92 & 79.24 \\
          & EDGE  & 50    & 68.29 & 3.12{\tiny~(+1.87)} & 79.36 & 1.25  & 61.28 & 46.25 & 71.82 & 29.69 & 73.38 & \textbf{1.56}  & 79.26 \\
          & IBA   & 66.28 & 78.21 & \textbf{7.7}{\tiny~(-2.38)} & 78.87 & 52.08 & 68.95 & 70.97 & 68.31 & 12.54 & 77.47 & 10.08 & 72.65 \\
    \midrule
    \multirow{6}[2]{*}{VGG/GTSRB} & Pattern & 80.9  & 72.49 & \textbf{1.01}{\tiny~(-5.42)} & 79.35 & 6.70  & 77.31 & 99.96 & 79.54 & 99.07 & 79.28 & 6.43  & 82.19 \\
          & Noise & 89.46 & 78.97 & \textbf{0.89}{\tiny~(-1.8)} & 79.37 & 15.80 & 80.53 & 37.59 & 87.99 & 16.09 & 83.79 & 2.69  & 73.47 \\
          & DBA   & 46.76 & 72.9  & \textbf{0.93}{\tiny~(-17.9)} & 78.50 & 24.83 & 79.09 & 26.52 & 78.44 & 18.83 & 82.44 & 31.34 & 73.46 \\
          & DARK  & 99.95 & 82.47 & 1.36{\tiny~(+0.81)} & 78.04 & 99.84 & 78.49 & 92.55 & 88.10 & 97.85 & 77.50 & \textbf{0.55}  & 67.51 \\
          & 3DFed & 99.81 & 78.24 & \textbf{1.12}{\tiny~(-41.65)} & 81.20 & 100 & 79.69 & 99.65 & 78.49 & 42.77 & 79.96 & 94.73 & 72.03 \\
          & IBA   & 68.97 & 74    & \textbf{0.02}{\tiny~(-0.61)} & 83.09 & 24.33 & 82.01 & 62.40 & 74.33 & 28.35 & 78.80 & 0.63  & 77.70 \\
    \midrule
    \multirow{6}[2]{*}{RESNET/GTSRB} & Pattern & 99.36 & 79.51 & \textbf{5.65}{\tiny~(-0.07)} & 69.80 & 22.11 & 79.06 & 45.19 & 44.93 & 14.29 & 79.16 & 5.72  & 66.49 \\
          & Noise & 24.79 & 80.11 & 2.5{\tiny~(+1.97)} & 81.01 & 31.64 & 82.61 & 0.67  & 63.52 & 26.48 & 82.68 & \textbf{0.53}  & 68.77 \\
          & DBA   & 56.84 & 77.16 & \textbf{1.19}{\tiny~(-0.78)} & 78.79 & 5.49  & 75.82 & 12.97 & 46.43 & 1.97  & 79.35 & 12.74 & 76.29 \\
          & DARK  & 78.25 & 79.41 & \textbf{0.49}{\tiny~(-2.21)} & 82.06 & 55.92 & 79.16 & 2.70  & 63.29 & 8.17  & 78.81 & 3.47  & 65.81 \\
          & 3DFed & 71.02 & 69.37 & \textbf{1.42}{\tiny~(-2.42)} & 82.98 & 71.61 & 80.32 & 45.69 & 51.21 & 3.84  & 75.69 & 10.88 & 72.40 \\
          & IBA   & 62.01 & 80.01 & 0.69{\tiny~(+0.28)} & 80.51 & 12.44 & 77.60 & 25.56 & 59.03 & 15.70 & 74.92 & \textbf{0.41}  & 78.80 \\
    \midrule
    \multirow{6}[2]{*}{RESNET/CIFAR100} & Pattern & 79.82 & 29.21 & \textbf{1.69}{\tiny~(-15.8)} & 30.56 & 27.01 & 29.71 & 60.20 & 19.43 & 34.21 & 19.73 & 17.49 & 27.78 \\
          & Noise & 66.24 & 31.01 & 3.5{\tiny~(+1.01)} & 30.72 & 15.58 & 30.86 & 12.57 & 25.99 & 2.49  & 30.22 & \textbf{2.51}  & 30.25 \\
          & DBA   & 35.2  & 29.61 & \textbf{1.03}{\tiny~(-1.19)} & 31.19 & 8.56  & 28.29 & 38.72 & 20.17 & 2.22  & 20.59 & 10.94 & 29.73 \\
          & DARK  & 53.79 & 27.95 & 0.76{\tiny~(+0.2)} & 30.19 & \textbf{0.56}  & 27.30 & 26.64 & 22.32 & 90.49 & 20.40 & 5.06  & 27.43 \\
          & 3DFed    & 63.99 & 29.93 & \textbf{0.98}{\tiny~(-3.75)} & 31.83 & 4.73  & 29.93 & 84.02 & 21.39 & 5.16  & 16.05 & 14.42 & 29.60 \\
          & IBA   & 57.3  & 29.49 & \textbf{0.24}{\tiny~(-1.24)} & 20.01 & 1.48  & 30.67 & 55.29 & 22.47 & 37.10 & 22.94 & 17.62 & 29.80 \\
    \midrule
    \multirow{7}[2]{*}{VIT/CIFAR10} & Pattern & 75    & 44.57 & \textbf{9.89}{\tiny~(-4.81)} & 43.01 & 29.71 & 49.63 & 14.70 & 43.94 & 26.13 & 42.35 & 24.11 & 46.29 \\
          & Noise & 38.89 & 53.57 & \textbf{9.68}{\tiny~(-0.04)} & 44.38 & 57.78 & 46.67 & 9.72  & 45.86 & 21.17 & 40.54 & 12.84 & 47.81 \\
          & DBA   & 15.21 & 46.27 & 8.6{\tiny~(+4.75)} & 43.66 & \textbf{3.85}  & 51.39 & 8.05  & 42.63 & 17.18 & 41.52 & 8.92  & 48.57 \\
          & DARK  & 20.95 & 46.17 & 11.42{\tiny~(+4.85)} & 42.83 & 15.32 & 40.02 & 15.68 & 43.25 & \textbf{6.57}  & 43.28 & 20.60 & 42.11 \\
          & 3DFed & 84.5  & 52.35 & \textbf{5.79}{\tiny~(-6.36)} & 46.19 & 90.77 & 50.76 & 19.33 & 42.52 & 12.15 & 42.10 & 16.22 & 44.28 \\
          & EDGE  & 48.69 & 51.32 & 18.23{\tiny~(+17.65)} & 45.92 & 48.90 & 41.09 & 5.95  & 42.62 & 10.01 & 44.73 & \textbf{0.58}  & 42.90 \\
          & IBA   & 49.92 & 48.05 & \textbf{1.93}{\tiny~(-5.84)} & 41.77 & 7.77  & 47.46 & 24.00 & 39.26 & 17.78 & 45.22 & 9.39  & 44.06 \\
    \midrule
    Average & -     & 62.43  & 69.44  & \textbf{2.79}{\tiny~(-8.70)} & 69.58  & 29.49  & 68.69  & 41.73  & 64.66  & 29.80  & 68.08  & 11.48  & 67.56  \\
    \bottomrule
    \end{tabular}%
  \label{tab:baseline}%
\end{table*}%

\begin{table}[htbp]
  \centering
  \caption{Backdoor detection accuracy and false positive rate under different non-i.i.d. setting (ACC/FPR/\textbf{ASR}, \textbf{BOLD} for best).}
  \belowrulesep=0pt
  \aboverulesep=0pt
  \renewcommand{\arraystretch}{1}
    \setlength{\extrarowheight}{-2pt}
  \addtolength{\jot}{-2pt}
\begin{tabular}{c|cc|cc}
    \toprule
    \multirow{2}[2]{*}{$\alpha$} & \multicolumn{2}{c|}{3DFed} & \multicolumn{2}{c}{Mirage} \\
\cmidrule{2-5}    & \sys & Tracer & \sys & Tracer \\
    \midrule
    1.0    & 99.2/0.15/\textbf{1.36} & 52.1/5.32/13.9 & 94.7/0.22/\textbf{2.03} & 47.7/5.92/8.00 \\
    0.6   & 95.9/0.39/\textbf{1.42} & 29.4/7.84/21.8 & 84.2/1.86/\textbf{2.69} & 44.7/6.07/10.2 \\
    0.5   & 94.2/0.64/\textbf{2.15} & 28.4/7.95/23.7 & 83.3/2.11/\textbf{2.84} & 30.1/7.26/14.7 \\
    0.4   & 97.7/0.30/\textbf{2.80} & 21.1/8.77/46.4 & 56.7/2.57/\textbf{6.92} & 22.9/7.93/15.8 \\
    0.3   & 53.6/5.71/\textbf{10.4} & 31.1/8.11/27.3 & 59.0/3.68/\textbf{11.9} & 20.1/8.51/18.3 \\
    0.2   & 51.4/6.32/\textbf{18.5} & 24.7/8.36/41.4 & 55.3/3.98/\textbf{14.2} & 20.4/8.03/19.1 \\
    \bottomrule
    \end{tabular}%
  \label{tab:noniid}%
\end{table}%

\subsection{Setting}
We evaluate our approach across diverse vision tasks to validate the effectiveness and robustness claimed on \sys. 
We conduct experiments on five datasets, namely \textbf{MNIST}, \textbf{FMNIST}, \textbf{CIFAR10}, \textbf{CIFAR100} and \textbf{GTSRB}.
We also evaluate the generalizablity of the method based on various popular model architectures, including CNN-based \textbf{LeNet}, \textbf{VGG16}, \textbf{ResNet20} to Transformer-based \textbf{ViTtiny}.
We conduct our experiments on the platform equipped with 12600K CPU, 64GB RAM and Nvidia RTX 2080 Ti.
The server holds small portion of evaluation datasets, each containing about 500 samples, covering all the labels. Data distribution is generated by the Dirichlet parameter $\alpha = 0.5$ in default.

\subsection{Detection Accuracy}

In this section, we thoroughly evaluate \sys’s detection performance against a diverse set of backdoor attack strategies across five benchmark datasets.
We consider seven representative attack strategies, introduced as follows:
\begin{itemize}
    \item \textbf{Single}: A standard backdoor attack that applies a fixed $3 \times 3$ pixel trigger pattern directly to the input samples~\cite{bagdasaryanHowBackdoorFederated2020}.  
    \item \textbf{Noise}: This attack employs an input-size aligned noise mask that is nearly imperceptible to humans but easily learnable by neural networks~\cite{liaoBackdoorEmbeddingConvolutional2018}.  
    \item \textbf{DBA (Distributed Backdoor Attack)}: Exploits the collaborative nature of FL by coordinating multiple malicious clients, each embedding a fragment of a global trigger~\cite{xieDBADistributedBackdoor2019}.  
    \item \textbf{DARKFed}: A data-free backdoor attack leveraging representation learning; it replaces the local training data with synthetic samples distilled from noise~\cite{liDarkFedDatafreeBackdoor2024}.  
    \item \textbf{3DFed}: An adaptive backdoor strategy that implants a detector within model weights to measure the effectiveness of the trigger, dynamically adjusting the attack strength based on feedback~\cite{li3DFedAdaptiveExtensible2023}.  
    \item \textbf{IBA (Imperceptible Backdoor Attack)}: Trains a U-Net-based trigger generator using input embeddings. The learned triggers are imperceptible and shared among adversaries~\cite{zhongImperceptibleBackdoorAttack2022}.  
    \item \textbf{Edge}: A stealthy attack that avoids explicit trigger patterns. Instead, it exploits the distributional gap between head and tail classes in imbalanced datasets~\cite{wangAttackTailsYes2020}.
\end{itemize}
For practical evaluation, we simulate three federated learning scenarios, including (1) 10\% malicious clients among 20 total clients, (2) 10\% malicious clients among 40 total clients, and (3) 15\% malicious clients among 20 total clients. 
To analyze the contribution of the average-gradient based selector, we conduct ablation studies comparing detection performance using only the \textit{Circuit-mask (C)} versus a combined \textit{Circuit-mask + AG-mask (C+AG)} approach, which results in different residual weight sizes.  
A fraction $x \times 100\%$ of the total model parameters in average is indicated through \textit{Params(\%)}.
The FL training process is conducted over 100 rounds, with backdoor injection starting at round 5. 
Early-stage detection is particularly challenging due to highly divergent model updates.
Meanwhile, adversaries must carefully balance stealthiness and effectiveness by tuning the injected perturbations.
Not all attacks are compatible with every model-dataset pair; incompatible combinations are excluded to avoid misleading conclusions.
Detection accuracy and false positive rates are summarized in Tab.~\ref{tab:acc}, where detection accuracy is defined as 
$ACC = \frac{r_{\text{correct}}}{r_{\text{total}}}$, with $r_{\text{correct}}$ representing rounds correctly identifying malicious clients.

The experimental results demonstrate that \sys consistently achieves high detection accuracy across most scenarios, with over 90\% accuracy on average in the majority of task-model combinations.  
The worst-case performance occurs under the \textbf{DARKFed} attack using the \textbf{ViT-Tiny} model on \textbf{CIFAR-10}, where detection accuracy drops to 65\%. 
This is primarily due to the ViT architecture’s complexity and the high dimensionality introduced by attention mechanisms, which complicates parameter disentanglement. 
Nonetheless, recent work~\cite{yuanYouAreCatching2023} indicates that backdoor attacks against ViT models are not only harder to detect but also less effective at achieving high attack success rates (ASR), compared to CNN-based models.
In the next section, we demonstrate that despite mild detection accuracy in certain settings, \sys still achieves substantial attack suppression and outperforms prior state-of-the-art defenses in minimizing ASR across a wide range of attack scenarios targeting ViT.
Notably, the residual weight sizes reported at the top of the table reflect the parameter reduction achieved by the Circuit Mask and Circuit+AG Mask, ranging from 20\%–40\% and 5\%–20\%, respectively.

\subsection{Baseline Comparison}

To evaluate the practical effectiveness of \sys, we compare its secured Main Task Accuracy (MTA) and Attack Success Rate (ASR) against the previously discussed attack strategies, and benchmark it against four recent defense frameworks: \textbf{Multi-Krum} (KRUM)~\cite{shejwalkarManipulatingByzantineOptimizing2021}, \textbf{Robust Learning Rate} (RLR)~\cite{ozdayiDefendingBackdoorsFederated2021}, \textbf{FLTracer}~\cite{zhangFLTracerAccuratePoisoning2024}, and \textbf{FLAME}~\cite{nguyenFLAMETamingBackdoors2022}.

As shown in Table~\ref{tab:baseline}, \sys demonstrates strong performance comparing to other benchmarks, achieving average ASR of 2.79\% (outperforming 8.7\% on previous SoTA) while maintaining competitive MTA of 69\% (consistent with nodefense).
This suggests the method effectively neutralizes backdoor attacks without significantly compromising model utility.
By comparing across specific attack strategies, we find that Edge attack and IBA attack are the most challenging ones for other defense methods, which either causes MTA loss or fails to defend against the attacks.
\sys still achieves leading results across most scenarios, except on ViT-Edge attacks, where performance degrades due to its long-tail distribution-based injection strategy resembling a new class introduction rather than typical backdoor samples.

\subsection{Non-i.i.d. Evaluation}
\label{sec:noniideval}
With increased local data distribution divergence, recent sophisticated attacks~\cite{liInfightingDarkMultiLabel2025} can effectively hide their update dynamics, enabling more stealthy attacks that blend seamlessly with legitimate heterogeneous updates.
Therefore, in this section, we empirically evaluate \sys's robustness in heterogeneous data scenarios against sophisticated attacks.
We conduct experiments across different client data distribution settings using the GTSRB dataset with ResNet architecture. 
We consider two attack methods: the standard \textbf{3DFed} backdoor attack and the more advanced in-distribution projecting attack namely \textbf{Mirage}~\cite{liInfightingDarkMultiLabel2025}.
Mirage is particularly difficult to defend against in non-i.i.d. scenarios, as it crafts the backdoor perturbation to align with in-distribution characteristics, allowing it to blend naturally with benign client updates.

The comprehensive robustness evaluation results are presented in Table~\ref{tab:noniid}. 
The results reveal that detection accuracy decreases as the Dirichlet parameter $\alpha$ declines (indicating more severe non-i.i.d. conditions), yet our method maintains over 53\% detection accuracy even under extremely heterogeneous data distributions ($\alpha = 0.3$) and still achieves ASR suppression down to 10.4\% (3DFed) and 14.2\% (Mirage). 
This drop in detection accuracy but acceptable ASR under extreme non-i.i.d. conditions is expected, as statistical heterogeneity inherently provides both camouflage and interference to malicious updates in the case of ID projection attacks.
In summary, \sys demonstrates considerable performance across various distribution settings, validating its effectiveness in realistic FL scenarios with diverse data heterogeneity.

\section{Conclusion}
In this work, we propose \sys, a lightweight and adaptive backdoor detection framework tailored for FL applications. 
By leveraging circuit discovery to prune main task-specific subnetworks and gradient-based layer selector to select task-critical layers, \sys effectively isolates backdoor-relevant parameters from noisy client updates. 
Our theoretical analysis based on Neural Tangent Kernel (NTK) further justifies the orthogonality between backdoor and clean task updates, underpinning \sys’s effectiveness to robustly identify malicious behaviors.
Extensive experiments across diverse models, datasets, and attack scenarios demonstrate that \sys outperforms state-of-the-art defenses in general, significantly reducing attack success rates while maintaining high main task accuracy even under highly heterogeneous data distributions. 
This work advances the granularity and adaptivity of FL systems against evolving backdoor threats, offering a practical solution for real-world deployments.
Future research directions include enhancing \sys's defensive capabilities on Transformer-based backbone models.

\section*{Acknowledgment}
{
We thank the anonymous reviewers for their constructive comments and suggestions. This work is supported in part by the National Natural Science Foundation of China (NSFC) under Grant Nos. 62232004, 92467205, 62502086, and U25A6024, the Natural Science Foundation of Jiangsu Province under Grant No. BK20251295, the Start-up Research Fund of Southeast University under Grant No. RF1028624178, the Jiangsu Provincial Key Laboratory of Network and Information Security under Grant No. BM2003201, the Key Laboratory of Computer Network and Information Integration of Ministry of Education of China under Grant No. 93K-9, and the Collaborative Innovation Center of Novel Software Technology and Industrialization. We also acknowledge the support of the Big Data Computing Center of Southeast University.
}

\bibliographystyle{IEEEtran}
\bibliography{reference}

\end{document}